\documentclass[11pt,a4paper]{article}

\usepackage[T1]{fontenc}
\usepackage[utf8]{inputenc}
\usepackage[english]{babel}
\usepackage{amsmath,amssymb}
\usepackage{graphicx}
\usepackage{booktabs}
\usepackage{array}
\usepackage[margin=1in]{geometry}
\usepackage{microtype}
\usepackage{times}
\usepackage{hyperref}
\hypersetup{hidelinks}

\usepackage{xurl}
\begin{document}

\title{TOBA Aksara: A Language Model Learns to Read Traditional Script}

\author{%
  Kevin Siringoringo\footnotemark[2]
  \and
  Andhika Bernard Lumbantobing\footnotemark[3]
  \and
  Hokky Situngkir\footnotemark[1]
}


\maketitle

\begin{abstract}
Much of the knowledge of the Indonesian archipelago (Nusantara) is preserved in manuscripts written in regional scripts. Reading them requires not only recognizing the shapes of the characters but also knowing the language. Language models for several Indonesian regional languages already hold this knowledge, learned from Latin-script text corpora, yet to the best of our knowledge they have not been used to read these scripts. We turn such a language model into a script reader. TOBA Aksara connects a visual encoder to TOBA LM, a 3.5-billion-parameter regional language model whose weights are kept frozen. At this stage, the model learns from texts of Batak pustaha manuscripts rendered as images in Batak script. An image-swap test indicates that its readings rely on the image being read. A pseudo-word test suggests that the model's linguistic knowledge operates at the word level: words known to the model are read far more accurately than pseudo-words. On rendered images from books not used in training, TOBA Aksara reads Batak script with a character error rate (CER) of 4.87\%. Our contributions are a script-reader architecture built on top of a frozen regional language model, and two tests that can be used to examine other script readers. These results lay the foundation for bringing TOBA Aksara to real manuscript images and to other Nusantara scripts.

\end{abstract}

{
  \renewcommand{\thefootnote}{\fnsymbol{footnote}}
  \footnotetext[2]{Bandung Fe Institute, \texttt{kevin@compsoc.bandungfe.net}}
  \footnotetext[3]{Bandung Fe Institute, \texttt{nad@compsoc.bandungfe.net}}
    \footnotetext[1]{AI Research Center IT Del \& Bandung Fe Institute, \texttt{hokky.situngkir@del.ac.id}}
}

\section{Introduction}\label{sec:intro}

Ancient manuscripts are a form of knowledge storage that records the development of languages, cultural practices, and the life of communities through the writing systems in use at the time. In Indonesia, manuscript traditions developed in a variety of regional scripts, including Javanese, Balinese, Sundanese, Batak, and Lontara, which are part of the knowledge heritage and cultural identity of their speech communities~\cite{adilazuarda2025}. Digitization allows these manuscripts to be stored and accessed as images, whereas using their content for search, analysis, and language processing requires a further transformation into a textual representation. Converting images into text demands both the ability to read the script forms and an understanding of the language, yet the number of readers proficient in traditional scripts continues to decline~\cite{prasetiadi2023}. Preserving manuscripts therefore also means preserving access to the knowledge stored in their writing systems.

Optical character recognition (OCR) and handwritten text recognition (HTR) can automate the reading of manuscripts, including historical documents with limited labeled data~\cite{vogler2022}. However, reading manuscripts must contend with diverse writing styles, damaged materials, and variation in languages and spelling conventions~\cite{semnani2025}, so visual information needs to be read together with its linguistic context. Multimodal models make this possible by connecting a visual encoder to a large language model (LLM)~\cite{li2023blip2,liu2023llava}, and CHURRO applies this approach to historical documents in a wide range of languages and scripts~\cite{semnani2025}.

Recognition of Nusantara scripts has progressed from the character level to the word and line levels. At the character level, CNNs have been applied to Javanese~\cite{susanto2023} and Batak Toba~\cite{pratama2023} scripts, and several architectures have been compared on ten Nusantara scripts~\cite{prasetiadi2023}. At the word and line levels, LSTMs have been used to read words in Balinese palm-leaf (lontar) manuscripts~\cite{kesiman2018}, and a CTC--CRNN has been used to read lines of typed Pegon text~\cite{ruldeviyani2024}. Resources are also becoming available, from DeepLontar~\cite{siahaan2022} to NusaAksara, which covers eight scripts in seven languages~\cite{adilazuarda2025}.

In these approaches, however, linguistic knowledge is acquired only from the training images, and at most is added in the form of syllable-based data augmentation~\cite{thuon2025}. Yet language models trained on Latin-script text corpora are already available for several regional languages~\cite{situngkir2026}, whereas labeled images of these scripts remain scarce. To the best of our knowledge, regional language models have never been used as readers of these scripts. The question, then, is how the regional-language knowledge that a language model has learned from text can be leveraged to read the scripts, particularly when paired images and transliterations are limited.

We build on TOBA LM, a language model for Indonesian regional languages designed around two linguistic choices~\cite{situngkir2026}. First, its tokenization is syllable-based, following the principles of traditional Indonesian scripts~\cite{lumbantobing2026}. Second, an n-gram memory called Engram stores patterns of two- and three-token syllable sequences to capture morpheme structure and word formation~\cite{situngkir2026}. In that work, TOBA LM was developed and evaluated on text only. The variant used here was trained on eight languages, including Batak Toba~\cite{toba35b}. Since the written units of Batak script are close to syllables, we investigate whether a language model built on syllable units can be connected to the graphical forms of the script, so that the same model can read regional-language text from images.

We build TOBA Aksara, a multimodal script reader, by connecting a visual encoder to TOBA LM as its language-model backbone. The model takes a text-line image as input and generates a sequence of tokens that is decoded into Latin-script text. As an implementation case, we test it on Batak script, an abugida writing system in which each consonant carries an inherent vowel. This vowel can be changed with a vowel sign or suppressed with the pangolat, and the characters are customarily written continuously without spaces between words~\cite{everson2008}.

At this stage, the model learns from the content of pustaha, the traditional Batak manuscripts: Latin transliterations of 90 books are rendered as line images in Batak script, and the source texts serve as transliteration targets. Four of the 90 books are held out from training and used as test material.

Our evaluation proceeds from how the model reads to the readings it produces. We first examine whether its outputs rely on the image (Section~\ref{sec:image}), because other vision-language models are known to rely on language priors, that is, linguistic patterns learned from the training data, rather than on the image content~\cite{agrawal2018vqacp,rohrbach2018hallucination}. We then examine how TOBA LM's linguistic knowledge shapes the readings, including when the image is hard to read (Section~\ref{sec:language}), and finally measure accuracy on books not used in training (Section~\ref{sec:testbooks}).

The contributions of this study are (1)~a script-reader architecture built on top of a frozen regional language model, which we apply to transliterate Batak Toba script into Latin-script text (Section~\ref{sec:method}); and (2)~two tests for checking whether a model is reading or guessing, namely image swapping and pseudo-words. These tests indicate that the model's output relies on the image it reads, and that the model's linguistic knowledge lets it read words it knows far more accurately than pseudo-words (Sections~\ref{sec:image} and~\ref{sec:language}). Both tests can be applied to other script models. We position this study as a foundation: the ability to read the script is first tested under controlled conditions, before being carried over to scans of real pustaha manuscripts (Section~\ref{sec:limitations}).

\section{TOBA Aksara}\label{sec:method}

\begin{figure}[t]
\centering
\includegraphics[width=\textwidth]{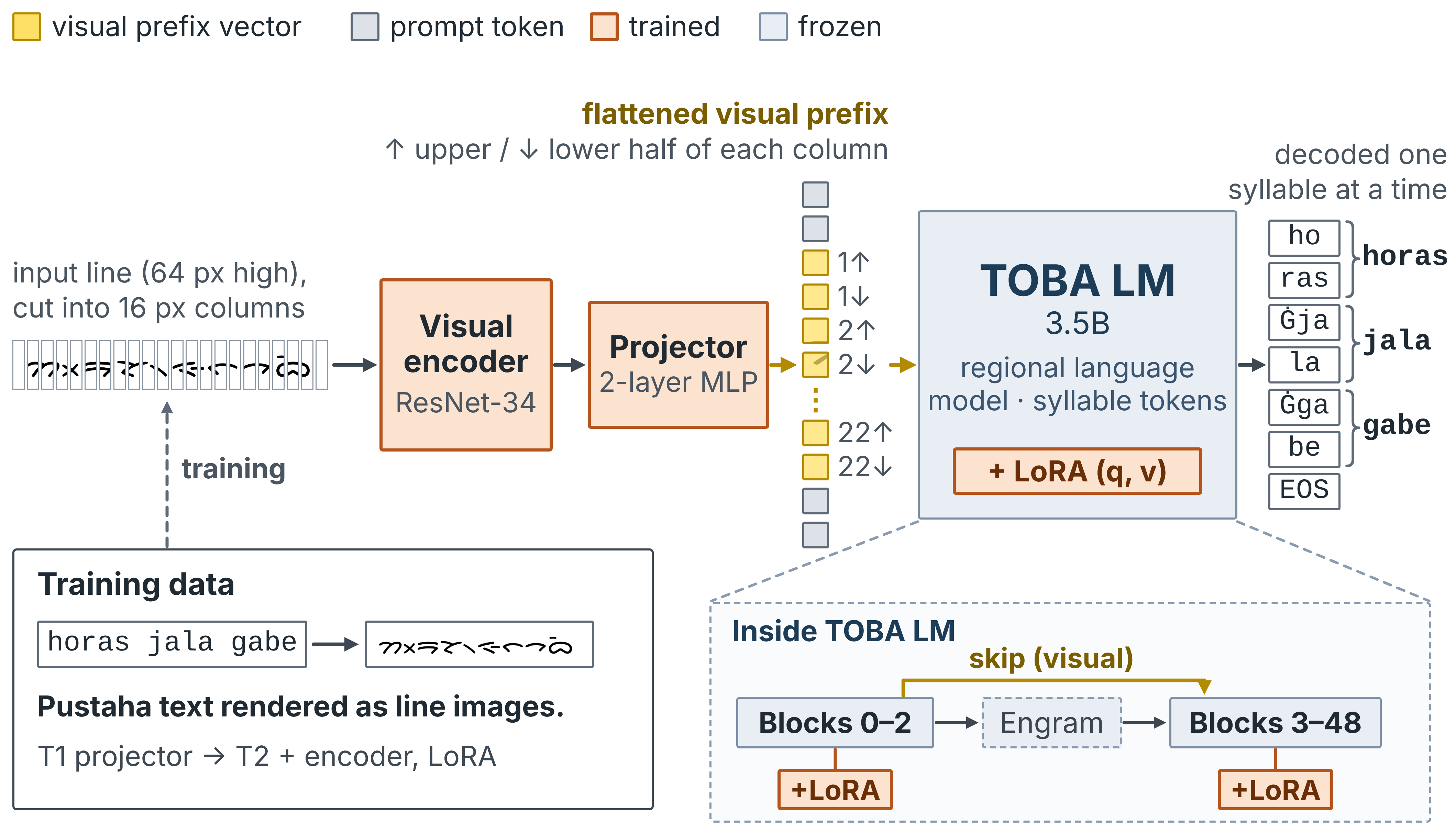}
\caption{Architecture of TOBA Aksara. The line image is read in 16-pixel columns. The visual encoder and projector convert it into a visual prefix of two vectors per column ($\uparrow$~upper half, $\downarrow$~lower half), which is inserted after the instruction tokens. TOBA LM is frozen; only LoRA (q, v) is trained inside it, and the Engram residual is not added at the visual-prefix positions. The output consists of syllable tokens; \.{G} marks a space before a word. The example input is rendered with the Noto Sans Batak font.}
\label{fig:architecture}
\end{figure}

TOBA Aksara transliterates line images in Batak script into Latin-script text. Figure~\ref{fig:architecture} summarizes its architecture. In essence, the image is converted into a visual prefix, a sequence of vectors that occupies token-embedding positions in the input of TOBA LM, so that the language model, whose weights are frozen, can generate text conditioned on the image. The components that form this prefix are described in Section~\ref{sec:prefix}.

This design follows one of three ways of involving a language model in reading text from images. The first uses a pretrained language model as a decoder that is trained jointly with an image recognizer~\cite{li2023trocr}. The second uses a language model to correct the output of a recognizer~\cite{fang2021abinet,rijhwani2020ocr,rijhwani2021lexically}. The third feeds visual input, in the form of a sequence of vectors, to a pretrained language model~\cite{tsimpoukelli2021frozen,li2023blip2,liu2023llava}. We adopt the third approach so that TOBA LM can read images directly within a single model, without a separate recognizer, while its weights remain frozen (Section~\ref{sec:backbone}).

\subsection{TOBA LM as a Regional-Language Backbone}\label{sec:backbone}

The design principle of TOBA Aksara is to add the ability to read images without altering the linguistic knowledge already held by the backbone. The backbone is TOBA LM, a 3.5-billion-parameter decoder model for eight languages, including Batak Toba, with syllable tokenization and Engram memory (Section~\ref{sec:intro})~\cite{situngkir2026,toba35b}. All of its original weights, including Engram, are frozen. The image pathway and the text pathway are kept separate in three ways.

First, adaptation is performed only through LoRA~\cite{hu2022lora} on the query and value projections in all 49 blocks (Equation~\eqref{eq:lora}, Table~\ref{tab:config}). Second, these adapters are active only for requests that contain an image, whereas plain-text requests use the base weights. Third, Engram is not applied at the visual-prefix positions. These positions are masked in the memory pathway, so that Engram processes only text tokens, while self-attention still attends to the visual prefix. As a result, the weights that store the linguistic knowledge of TOBA LM remain unchanged, and the influence of this knowledge on the readings is tested in Section~\ref{sec:language}.

\subsection{Connecting Images to TOBA LM}\label{sec:prefix}

For a line image $I$ with a height of 64 pixels and a width of $W$ pixels, we define the visual encoder $g_{\theta_{\mathrm{enc}}}$ as a function that maps the image to a feature map $F = g_{\theta_{\mathrm{enc}}}(I) \in \mathbb{R}^{4 \times C \times d_v}$, where $C = \lceil W/16 \rceil$ is the number of columns and $d_v$ is the feature dimension. The encoder is a ResNet-34 CNN~\cite{he2016resnet} initialized with ImageNet weights. We chose this architecture because it is simple, widely used, and can directly accept line images of varying widths. Other encoders, such as vision transformers, could also be plugged into this design without modifying TOBA LM. The stride of the first block in the fourth stage of ResNet-34 is changed from 2 to 1 so that the feature map retains four rows. The 512-dimensional feature at each location is then linearly projected to $d_v$ dimensions and normalized with LayerNorm. For each column $c$, the top two rows and the bottom two rows are each averaged:
\begin{equation}
  \begin{aligned}
  &h_c^{\uparrow} = \tfrac{1}{2}\left(F_{1,c} + F_{2,c}\right), \quad
   h_c^{\downarrow} = \tfrac{1}{2}\left(F_{3,c} + F_{4,c}\right),\\
  &H_v = \left(h_1^{\uparrow}, h_1^{\downarrow}, \dots, h_C^{\uparrow}, h_C^{\downarrow}\right) \in \mathbb{R}^{2C \times d_v}
  \end{aligned}
  \label{eq:encoder}
\end{equation}

Each column yields two vectors, so an image yields $2C$ vectors, at most 128. This upper--lower split preserves vertical position information within a column, which is relevant for Batak script because some of its marks, such as the vowel sign e, are written above the base character~\cite{ishida2026}. The column-wise, left-to-right ordering follows the reading direction of the script. The projector $P_{\theta_{\mathrm{proj}}} : \mathbb{R}^{2C \times d_v} \to \mathbb{R}^{2C \times d}$ then maps each vector to the embedding dimension of TOBA LM, $d$:
\begin{equation}
  Z_v = P_{\theta_{\mathrm{proj}}}(H_v), \quad
  P_{\theta_{\mathrm{proj}}}(h) = W_2 \cdot \operatorname{GELU}\left(W_1 \cdot \operatorname{LN}(h) + b_1\right) + b_2
  \label{eq:projector}
\end{equation}
where $W_1$, $W_2$, $b_1$, and $b_2$ are the parameters of a two-layer MLP, and $Z_v$ is the visual prefix that TOBA LM receives as input context. The weights of TOBA LM, which we denote by $\theta_{\mathrm{LM}}$, are not modified. To enable TOBA LM to make use of the visual prefix, every query and value projection matrix $W_0 \in \mathbb{R}^{m \times n}$ in all of its blocks is given a LoRA adaptation~\cite{hu2022lora}:
\begin{equation}
  W = W_0 + \frac{\alpha}{r} B A, \qquad
  B \in \mathbb{R}^{m \times r},\; A \in \mathbb{R}^{r \times n},\; r \ll \min(m, n)
  \label{eq:lora}
\end{equation}
where $r$ is the adaptation rank and $\alpha$ is a scaling factor. The matrices $A$ and $B$ from all blocks constitute the parameters $\theta_{\mathrm{LoRA}}$. The visual prefix is inserted after the instruction tokens so that it precedes the generated text. The input to TOBA LM is
\begin{equation}
  X = \left[E_{\mathrm{instr}};\, Z_v;\, E_{\mathrm{lang}}\right]
  \label{eq:input}
\end{equation}
where $E_{\mathrm{instr}}$ denotes the embeddings of the beginning-of-sequence token and the fixed instruction ``Salin ke huruf Latin.'' (`Copy into Latin letters.'), $E_{\mathrm{lang}}$ denotes the embeddings of the answer-start marker token and the Batak Toba language token, and the semicolons denote sequence concatenation. Because TOBA LM was trained on eight languages, this language token specifies the requested output language. TOBA LM then generates text autoregressively:
\begin{equation}
  P(Y \mid I) = \prod_{t=1}^{T} P_{\theta_{\mathrm{LM}},\, \theta_{\mathrm{LoRA}}}\left(y_t \mid y_{<t}, X\right)
  \label{eq:autoregressive}
\end{equation}
where $Y = (y_1, \dots, y_T)$ is the output sequence of syllable tokens, terminated by an end-of-sequence (EOS) token, and $y_{<t}$ denotes the previously generated tokens. The values of $d_v$, $d$, $r$, and $\alpha$ are summarized in Table~\ref{tab:config}.

\subsection{Training Data}\label{sec:data}

Because labeled manuscript images are still difficult to obtain, the training data at this stage are created by rendering text into images, a common practice for training text recognizers~\cite{jaderberg2014synth}. The source texts are Latin transliterations of pustaha manuscripts from the 86 training books. Each line is split at punctuation marks and numerals, which are then removed from the reference text, and segments wider than 1,024 pixels are further split at word boundaries. Each segment is converted into Batak script using a fixed rule table that maps Latin syllables to Unicode Batak characters (e.g., \emph{horas} is syllabified into \emph{ho} and \emph{ras}). Lines containing syllables not covered by the table are discarded.

\begin{figure}[t]
\centering
\includegraphics[width=\textwidth]{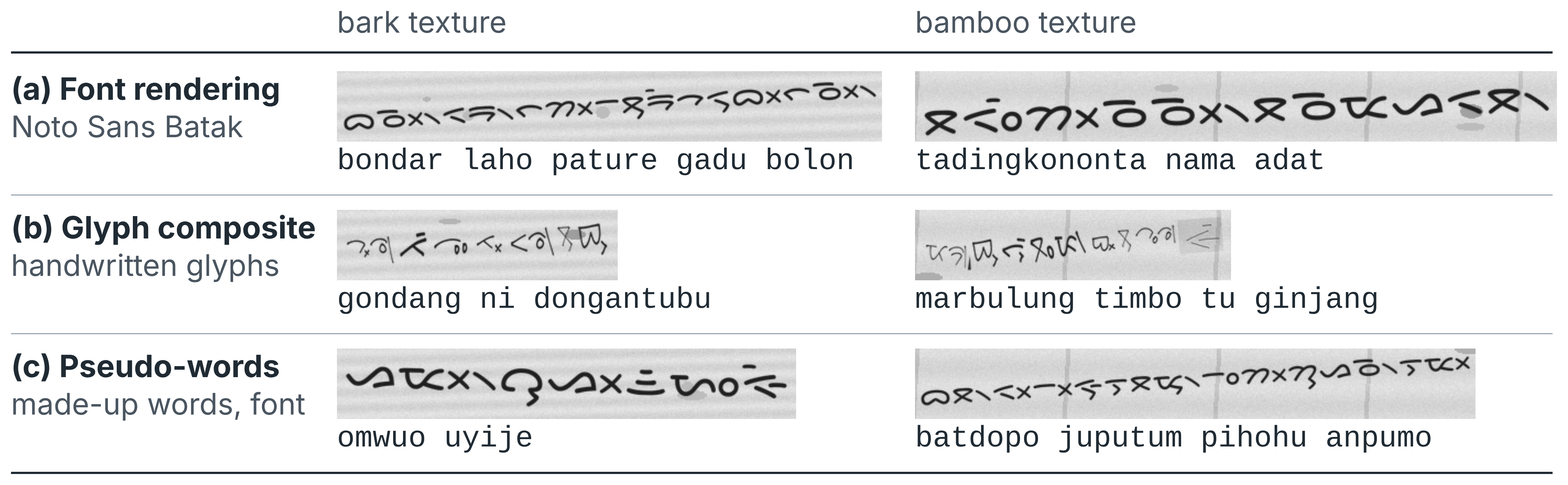}
\caption{Example training images for each data type, with their reference texts: (a)~Noto Sans Batak font rendering, (b)~glyph composite assembled from handwritten glyph crops, and (c)~font-based line of pseudo-words. The left and right columns show the bark and bamboo textures, respectively. All images are also subjected to random rotation, noise, and stains.}
\label{fig:data}
\end{figure}

The segments are rendered into 64-pixel-high line images via one of two paths, chosen per source line (Figure~\ref{fig:data}): glyph composites assembled from handwritten glyph crops taken from two open Batak script datasets~\cite{aksarabatak2024,yolov8aksarabatak2025}, if every syllable in the line has glyph samples, or the Noto Sans Batak font otherwise. The script is written continuously without spaces between words~\cite{everson2008}, whereas the reference text retains spaces, so the model has to learn word segmentation. Each image is augmented with random rotation of up to $\pm 5^{\circ}$, a synthetic bark or bamboo texture, Gaussian noise, and one to four stains.

We also add pseudo-word images (Figure~\ref{fig:data}c) amounting to 10\% of the number of pustaha text images, so that the model reads the script forms rather than merely guessing from linguistic knowledge. Pseudo-words are composed of Batak script syllables; candidates that are identical to a real word, or differ from one by only a single letter, are discarded. The list of real words is drawn from the Batak Toba Wikipedia, the texts of the 90 pustaha books, and the TOBA LM lexicon, that is, the vocabulary compiled from its pretraining corpus.

The final training set comprises 431,747 images: 241,213 glyph-composite images and 151,239 font images from pustaha texts, plus 39,295 font-based pseudo-word images. A total of 500 images from the training books are held out as validation data, sharing no source lines with the training data. Test images from the other four pustaha books are rendered via the same two paths (Section~\ref{sec:experiments}).

\subsection{Training}\label{sec:training}

The trainable components are optimized with a cross-entropy loss against the reference text. For an image $I$ with reference text $Y^{*} = (y^{*}_{1}, \dots, y^{*}_{T})$, the loss is
\begin{equation}
  \begin{aligned}
  &\mathcal{L}(\theta) = -\frac{1}{T} \sum_{t=1}^{T} \log P_{\theta}\left(y^{*}_{t} \mid y^{*}_{<t}, X\right),\\
  &\theta = \left\{\theta_{\mathrm{enc}}, \theta_{\mathrm{proj}}, \theta_{\mathrm{LoRA}}\right\}
  \end{aligned}
  \label{eq:loss}
\end{equation}
where $P$ follows Equation~\eqref{eq:autoregressive} and $X$ is the input in Equation~\eqref{eq:input}. The loss is averaged over the tokens within an image and then over the batch. During training, TOBA LM receives the preceding reference tokens as context (teacher forcing). The TOBA LM weights $\theta_{\mathrm{LM}}$ are not part of $\theta$, so only about 0.93\% of the parameters are trained (Table~\ref{tab:config}). Gradients flow backward through TOBA LM without modifying it and update the visual encoder, the projector, and LoRA. Training proceeds in two stages. In stage T1, only $\theta_{\mathrm{proj}}$ is trained, to align the visual prefix with the embedding space of TOBA LM. In stage T2, all of $\theta$ is trained jointly. At inference time, text is generated with greedy decoding until the EOS token is produced.

\section{Experimental Setup}\label{sec:experiments}

All evaluations in Section~\ref{sec:results} use the same model, namely TOBA Aksara at the final training checkpoint, and are scored with the same measures. The test data consist of 5,009 images from 2,721 text segments in four pustaha books. Each segment is rendered via the font path and, if its glyph samples are available, also via the glyph-composite path, so a single segment can have two images.

\subsection{Metrics}\label{sec:metrics}

In all tests, the decoded Latin-script text (Section~\ref{sec:training}) is compared directly with the reference text, without case normalization. The basic measures are the character error rate (CER) and the word error rate (WER):
\begin{equation}
  \mathrm{CER} = 100 \times \frac{S + D + I}{N}
  \label{eq:cer}
\end{equation}
where $S$, $D$, and $I$ are the numbers of substitutions, deletions, and insertions given by the Levenshtein distance, summed over all images, and $N$ is the number of reference characters. Spaces are counted as characters, so word-segmentation errors also increase CER. WER is computed in the same way at the word level, with words delimited by spaces. Because insertions are counted, CER and WER can exceed 100\%. We also report the exact-match rate, that is, the percentage of images whose output is identical to the reference.

The 95\% confidence intervals (CIs) are obtained from 10,000 resamplings of segments within each test book, using the 2.5th and 97.5th percentiles; they therefore reflect variation in the test data for a single trained model.

\subsection{Implementation Details}\label{sec:implementation}

The model and training configuration is summarized in Table~\ref{tab:config}. The model was trained once, and the final checkpoint was fixed before the test data were read. The CER on the validation data reached 4.2\% at step 20,000 and did not decrease meaningfully thereafter until the end of training.

\begin{table}[!htb]
\caption{Configuration of TOBA Aksara.}
\label{tab:config}
\centering
\begin{tabular}{@{}l>{\raggedright\arraybackslash}p{8.4cm}@{}}
\toprule
Component & Value \\
\midrule
Backbone             & TOBA LM, 3.5 billion parameters~\cite{toba35b}, frozen; $d = 2{,}048$ \\
Visual encoder       & ResNet-34, ImageNet initialization; stage-4 stride $= 1$; $d_v = 384$; 21.48 million parameters \\
Projector            & Two-layer MLP, $384 \to 2{,}048 \to 2{,}048$; 4.99 million parameters \\
LoRA                 & Query and value in 49 blocks; $r = 16$, $\alpha = 16$; 6.42 million parameters \\
Trainable parameters & 32.89 million \\
Input                & Height 64 pixels, width $\le 1{,}024$ pixels, $\le 128$ prefix vectors \\
Stage T1             & Projector only; 512 steps; learning rate $5\times10^{-4}$ \\
Stage T2             & Encoder, projector, LoRA; 29,027 steps; learning rate $1\times10^{-4}$ for the encoder and $1.5\times10^{-4}$ for the projector and LoRA \\
Optimization         & AdamW, batch size 4, constant learning rate \\
Decoding             & Greedy, at most 48 tokens \\
Evaluation           & JiWER 4.0.0 (CER, WER) \\
\bottomrule
\end{tabular}
\end{table}

\section{Results}\label{sec:results}

We trace the sources of TOBA Aksara's readings, namely the image (Section~\ref{sec:image}) and the linguistic knowledge of TOBA LM (Section~\ref{sec:language}), and then measure its accuracy on the four test books (Section~\ref{sec:testbooks}).

\subsection{The Role of the Image in Reading}\label{sec:image}

Vision-language models are known to be able to produce outputs that appear correct without actually using the image. In visual question answering, model performance drops sharply when the answer distribution in the test data differs from that in the training data, because the models rely on priors from the training data~\cite{agrawal2018vqacp}. In image captioning, models mention objects that are not present in the image, and some of these errors likely stem from language priors~\cite{rohrbach2018hallucination}. To examine whether TOBA Aksara actually reads the image, we swap the input image for another line image and measure how much the output changes.

Each test image is swapped for another image whose reference text is different but which comes from the same book and the same rendering path, and the model's output is then compared with the reference text of the original image. The swap penalty is the difference in CER between the swapped-image and matched-image conditions:
\begin{equation}
  \Delta_{\mathrm{swap}} = \mathrm{CER}\left(\hat{Y}', Y^{*}\right) - \mathrm{CER}\left(\hat{Y}, Y^{*}\right)
  \label{eq:swap}
\end{equation}
where $Y^{*}$ is the reference text of the original image, $\hat{Y}$ is the output for the original image, and $\hat{Y}'$ is the output for the substitute image. The value of $\Delta_{\mathrm{swap}}$ approaches zero if the model ignores the image, and approaches the distance between two unrelated texts if its output is entirely determined by the image.

On the 5,009 test images, swapping raises the CER by 100.85 points, from 4.87\% on matched images (Section~\ref{sec:testbooks}) to more than 100\%, and not a single line is still read exactly. The penalty is of similar size on both rendering paths. This means that, on clear images, the output of TOBA Aksara is almost entirely determined by the image it reads.

\subsection{The Influence of Linguistic Knowledge}\label{sec:language}

Human readers recognize letters more easily within words than within letter strings that do not form words~\cite{reicher1969}. Since TOBA Aksara uses a language model as its reader, we examine whether the same holds for it.

The language test set consists of three versions of 475 segments from the test books: the original text, the same words in shuffled order, and pseudo-words. All words in the original text are listed in the TOBA LM lexicon. The pseudo-words, in contrast, are not listed in that lexicon and never appear in training, but their numbers of words and syllables are matched to those of the original text. Pseudo-words remove familiar words, whereas shuffling removes sentence context. If the model read only the script forms, all three versions would be read equally well. All three versions are rendered via the font path and read at five levels of Gaussian blur, ranging from clean images to a standard deviation of $\sigma = 2.0$ pixels; these levels were set on the validation data before the test data were read. For pseudo-words, we create three sets and report their mean.

\begin{figure}[!htb]
\centering
\includegraphics[width=\textwidth]{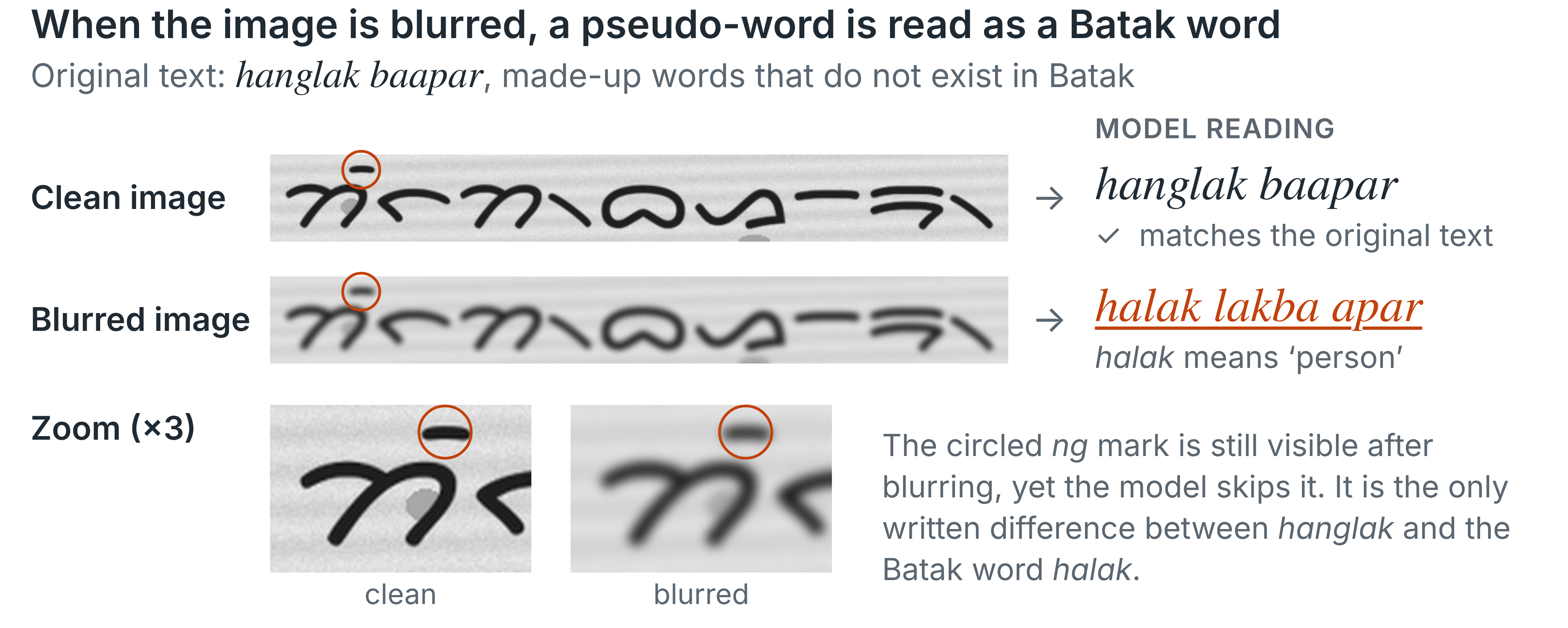}
\caption{Example of TOBA Aksara reading pseudo-words. The pseudo-words are read correctly on the clean image, but on the same image blurred with $\sigma = 2.0$, the model skips the \emph{ng} mark and reads the Batak word \emph{halak}. Readings that differ from the original text are marked in orange and underlined.}
\label{fig:example}
\end{figure}

On clean images, the original text is read with a CER of 5.9\%, far lower than the CER for pseudo-words (20.5\%; Table~\ref{tab:language}), whereas shuffling the word order has almost no effect. Thus, what helps the model is the words it knows rather than sentence context, just as human readers recognize letters more easily within words. Pseudo-words, which the model has never seen, are still read from their script forms. As the images become more blurred, the readings of all three versions deteriorate, but the advantage of familiar words persists at every blur level. Figure~\ref{fig:example} illustrates how this help works: the pseudo-word \emph{hanglak} is read correctly on the clean image, whereas on the most blurred image ($\sigma = 2.0$), when the mark above its first character is no longer picked up, the model reads it as \emph{halak} (`person'), a Batak word it knows.

\begin{table}[!htb]
\caption{Reading results on the language test set (CER, \%).}
\label{tab:language}
\centering
\begin{tabular}{@{}cccc@{}}
\toprule
$\sigma$ (pixels) & Original text & Shuffled order & Pseudo-words \\
\midrule
0   & 5.9  & 5.5  & 20.5  \\
0.5 & 5.8  & 6.7  & 20.4  \\
1.0 & 6.9  & 7.3  & 22.1  \\
1.5 & 20.2 & 22.1 & 36.4  \\
2.0 & 84.8 & 88.3 & 111.7 \\
\bottomrule
\end{tabular}
\end{table}

\subsection{Reading on the Test Books}\label{sec:testbooks}

On the four test books not used in training (Section~\ref{sec:experiments}), TOBA Aksara reads with a CER of 4.87\% (95\% CI 4.34--5.49), with 67.6\% of the images read exactly (Table~\ref{tab:testbooks}). The results are similar on both rendering paths. WER is higher than CER because a single character error is enough for a whole word to be counted as wrong, and misplaced word boundaries further widen the gap.

\begin{table}[!htb]
\caption{Reading results on the four test books.}
\label{tab:testbooks}
\centering
\setlength{\tabcolsep}{8pt}
\begin{tabular}{@{}lccc@{}}
\toprule
Rendering path  & Images & CER (\%) & WER (\%) \\
\midrule
Font            & 2,721 & 4.99 & 26.77 \\
Glyph composite & 2,288 & 4.73 & 25.17 \\
\midrule
All test data   & 5,009 & 4.87 & 26.05 \\
\bottomrule
\end{tabular}
\end{table}

\section{Discussion}\label{sec:discussion}

TOBA Aksara turns a regional language model into a script reader: TOBA LM is not retrained but is instead connected to a visual encoder and a projector. The results in Section~\ref{sec:results} indicate that such a reader relies on the image, uses its linguistic knowledge at the word level, and is able to read text from books not used in training.

This approach differs from two common directions. Previous readers of Nusantara scripts, for example those based on LSTMs~\cite{kesiman2018} or CTC~\cite{graves2006ctc,ruldeviyani2024}, have only as much linguistic knowledge as is implicit in their training data. On the other hand, linguistic knowledge is usually added as a separate component, either as a language model that refines the visual predictions~\cite{fang2021abinet} or as post-recognition correction for low-resource languages~\cite{rijhwani2020ocr}, including correction that exploits the vocabulary obtained from recognition~\cite{rijhwani2021lexically}. In TOBA Aksara, reading and linguistic knowledge reside within a single model. CHURRO adapts a general-purpose vision-language model to historical documents in many languages~\cite{semnani2025}; we instead start from a regional language model and train it to read images.

The help from linguistic knowledge is most pronounced for words known to the model, and it persists when images are blurred (Section~\ref{sec:language}). Such images are common in manuscripts, whose ink fades and whose materials deteriorate, so linguistic knowledge could help in reading passages of a manuscript that are hard to read. We hypothesize that part of this help stems from the design of TOBA LM itself, namely its syllable tokenization and its Engram memory, which stores patterns of two- and three-token syllable sequences~\cite{situngkir2026}. This hypothesis can be tested further through ablation studies.

Most of this approach does not depend on Batak script. The architecture, consisting of a visual encoder, a projector, and LoRA on top of a frozen language model, can be used for other scripts with minor adjustments. The same holds for generating synthetic images from Latin-script text. The image-swap test in Section~\ref{sec:image} requires only test images and model outputs, whereas the pseudo-word test in Section~\ref{sec:language} additionally requires a pseudo-word generator and a renderer; both can therefore be used to examine other script readers.

Three conditions must be met for this approach to be transferable. First, the language model must cover the language written in the script. TOBA LM was trained on eight languages~\cite{toba35b}, so this coverage determines which scripts can be tried first. Second, a source of glyphs or fonts is needed to render the images. Fonts are already available for scripts such as Javanese, Balinese, Sundanese, and Lontara, but scripts with stacked consonant forms (pasangan), such as Javanese and Balinese, require more complex rendering rules than Batak script does. Third, a Latin-script text corpus and a transliteration rule table for the language are needed. When these three conditions are met, adding a new script should in principle require only training a new visual encoder, projector, and LoRA, without retraining the language model.

\section{Limitations}\label{sec:limitations}

The evaluations we report use rendered images. The next step is to bring the visual side to images of printed text and to manuscript scans, using labeled images or adaptation without transcriptions~\cite{kang2020unsupervised,wolf2022selftraining}, without touching the frozen TOBA LM. All results in Section~\ref{sec:results} come from a single training run with an initial configuration, so there is still room for improvement. For example, blur could be added to the augmentation~\cite{atienza2021straug}, which currently does not include it (Section~\ref{sec:data}), and training could be repeated to measure run-to-run variation.

\section{Conclusion}\label{sec:conclusion}

This study starts from manuscripts in regional scripts whose reading requires linguistic knowledge. We turn a regional language model into their reader. The frozen TOBA LM is able to read Batak script, with readings that rely on the image. Its linguistic knowledge sharpens the readings of words it knows. A script reader built from a language model inherits the knowledge of that language model, and our two tests can be used to examine this in other scripts.

For TOBA LM, this study is a first step from text to images, and the next step is images of printed text and scans of pustaha manuscripts (Section~\ref{sec:limitations}). Because reading takes place within the same language model, other capabilities of TOBA LM, such as translation and question answering, could in principle be applied directly to the texts it reads. In this way, TOBA Aksara could develop from a script reader into a tool for studying the content of manuscripts.

\newcommand{\doi}[1]{\url{https://doi.org/#1}}

\end{document}